\documentclass[11pt,letterpaper]{article}
\usepackage[T1]{fontenc}
\usepackage{lmodern}
\usepackage[margin=0.91in,headheight=14pt,headsep=15pt,footskip=27pt]{geometry}
\usepackage{amsmath,amssymb,booktabs,graphicx,xcolor,microtype}
\usepackage{fancyhdr,titlesec}
\definecolor{navy}{HTML}{182F47}
\definecolor{teal}{HTML}{006C65}
\usepackage[colorlinks=true,linkcolor=teal,citecolor=teal,urlcolor=teal]{hyperref}
\hypersetup{pdftitle={ATG for LLMs: A Lightweight Approach to Backpropagation-Free Fine-Tuning Inspired by Arithmetic Tensor Geometry},pdfauthor={Takuya Fukatsu},pdfsubject={Forward-only language model adaptation and measurement of retention}}
\titleformat{\section}{\large\bfseries\color{navy}}{\thesection}{.75em}{}
\titleformat{\subsection}{\normalsize\bfseries\color{navy}}{\thesubsection}{.7em}{}
\titlespacing*{\section}{0pt}{2.0ex plus .4ex}{.8ex}
\titlespacing*{\subsection}{0pt}{1.6ex plus .3ex}{.6ex}
\titlespacing*{\paragraph}{0pt}{1.3ex plus .2ex}{.65em}
\newcommand{\unk}{\texttt{<unk>}}
\newcommand{\Nmark}{\texttt{N}}

\newcommand{\KL}{D_{\mathrm{KL}}}
\newcommand{\R}{\mathbb{R}}
\newcommand{\avg}{\mathop{\mathrm{mean}}}
\newcommand{\codeurl}{\url{https://github.com/tf1991-06/ATG4LLM}}
\begin{document}
\thispagestyle{plain}
\begin{center}
{\LARGE\bfseries\color{navy}ATG for LLMs: A Lightweight Approach to\\[3pt]
Backpropagation-Free Fine-Tuning Inspired by\\[3pt]
Arithmetic Tensor Geometry\par}
\vspace{9pt}
{\large Takuya Fukatsu}\\[2pt]
Proxima Technology Inc.\\[3pt]
{\footnotesize \href{https://creativecommons.org/licenses/by/4.0/}{\textcopyright{} 2026 Takuya Fukatsu \enspace$\cdot$\enspace CC BY 4.0}}
\end{center}
\begin{abstract}
I study backpropagation-free adaptation and retention in four Qwen3.5 models from 0.8B to 9B. I use local contrastive Hebbian updates and a final ridge regression. A cost inspired by arithmetic tensor geometry multiplies a Gram-matrix half-perimeter by log participation. At matched update norms, adding the cost changes five-token exact matches on 872 SST-2 examples from 756 to 769 at 0.8B, 768 to 782 at 2B, 820 to 821 at 4B and 831 to 831 at 9B. Training counts match except for one answer at 9B. Much of the gain concerns format. I then update the MLP down projection in all 24 blocks at 0.8B across three tasks without backpropagation. With two replay margins fixed, storing triangle area or the correct-code logit yields identical new-task correctness and similar frozen-classifier retention. On 768 further inputs, retention is 55.23\% and 55.12\%, respectively. A triangle anchored by class centroids detects lost classifier predictions with 0.759 AUROC versus 0.741 for centroid cosine shift. The interval for the difference includes zero. Among unchanged model choices, an exploratory analysis gives 0.720 for the triangle, 0.599 for output divergence and 0.723 for a simple combination of displacement and margin. For task identification, multiplying log participation by the within-text half-perimeter improves accuracy from 55.21\% to 68.40\%, below the 72.87\% of the half-perimeter alone.

\end{abstract}

\section{Introduction}
A model can learn to end an answer with the requested symbol while becoming worse at predicting ordinary text. It can preserve a token for an unknown word without preserving the missing word itself.

This paper studies a forward-only adaptation procedure with two stages. The first stage uses local correlations to update a language model throughout its depth. The second selects columns of the last multilayer perceptron (MLP) and solves a small supervised regression problem. The choice of columns depends on a pilot estimate of the benefit to the task, a penalty for changing predictions on auxiliary text, and an optional geometric cost. I call the procedure \emph{ATG4LLM} and compare the same procedure with and without the cost. I first test Qwen3.5-0.8B~\cite{qwen} on a short, fixed-format sentiment task. Section~\ref{sec:extension} extends the study to 2B, 4B and 9B and tests an alternative use of geometry in weighting protection examples. Section~\ref{sec:followup} isolates the contribution of the half-perimeter with fixed columns at 0.8B and compares two continuous penalties. In Section~\ref{sec:sequential}, I ask whether a geometric target helps preserve a classifier that the update never sees. Section~\ref{sec:signal} tests whether a triangle built from class centroids can reveal failures that leave the answer unchanged.

There are two identification problems. First, different updates can achieve the same training accuracy at different magnitudes. I therefore report a primary accuracy match and a second match that also controls the size of the additional update. Second, the score multiplies a geometric term by a dimension term. I separate them, refit the selected weights, and report when the geometry actually changes the model. An audit of preprocessing markers and a second corpus test whether the retention result extends beyond the original measurement.

\clearpage
\section{Background and scope}
\paragraph{Learning from forward passes.}
Forward-Forward trains layers using positive and negative inputs~\cite{ff}. Local contrastive plasticity offers another route to learning without propagating a global error through the network~\cite{local}. MeZO estimates a directional derivative from perturbed forward evaluations~\cite{mezo}. Recent work also studies associative changes in a pretrained language model~\cite{fung}. My method takes supervised token means at each layer and uses a closed-form final fit. It evaluates unperturbed activations and explicit candidate updates without a finite-difference gradient estimate.

\paragraph{Weight updates.}
LoRA factorizes a trainable change to pretrained matrices~\cite{lora}. Knowledge-editing work such as ROME uses direct changes to MLP weights~\cite{rome}. My update also admits a low-rank representation. Its factors come from token-conditioned statistics and ridge regression. At inference time they can be merged into the existing weights. I do not add an adapter, output head, neuron, or vocabulary item. The experiment evaluates neither a LoRA baseline nor the full optimization procedure of a knowledge editor.

\paragraph{Arithmetic tensor geometry.}
In the motivating work~\cite{atg}, an asymptotic wire lower bound for reproducing shared discrete indices involves the half-perimeter of a planar convex hull times the binary logarithm of the index cardinality. That analysis permits Euclidean and divisibility errors. Gokden~\cite{gokden} studies tensor restriction and token response in graph attention. Here, the three sites are normalized Gram matrices and the cardinality is replaced by a continuous participation ratio. No arithmetic error model or tensor restriction is imposed. The connection is a design analogy. The wire bound gives no guarantee about forgetting, generalization, or computational cost in this experiment.

\section{A two-stage update}
\subsection{Common local adaptation}
Let $\theta_0$ denote the original text model and $\theta_c$ the common adapted model. In a single teacher-forced pass through $\theta_0$, collect the presynaptic input and local output at each of five answer positions per example. The next token identifies the class used to pool each quantity. For a dense projection, the update correlates whitened input means with output means contrasted against the other target tokens. The dense updates have rank at most six before numerical rounding. Convolutions, normalization scales, recurrent parameters and the tied embedding have their own local rules. Appendix~\ref{app:implementation} gives the equations and fixed coefficients.

At 0.8B all 24 text blocks participate in this step. There are 320 text tensors with 752,393,024 scalar entries. The vision and auxiliary multi-token-prediction branches are outside the evaluated path. I disable autograd throughout, compute all local statistics before applying any updates, and then recompute features with $\theta_c$. The same $\theta_c$ is used in every arm. Thus the experiment isolates the score in the final block. It cannot estimate the benefit of applying a geometry penalty throughout the network.

\subsection{A pilot for each column group}
At 0.8B the last MLP output matrix $W\in\R^{1024\times3584}$ is divided into 28 disjoint groups of 128 consecutive input columns. For a column set $J$, I solve a ridge problem using the task inputs and auxiliary inputs with zero desired change. The target has one coordinate per distinct answer token. A matrix formed from the six corresponding embedding rows maps this fitted response into hidden-state space. Write $D_J$ for the resulting matrix padded with zeros outside $J$. The actual additional update is
\begin{equation}
  W \gets W + t\,d\,D_J/\|D_J\|_F,\qquad
  d=\|D_{\mathrm{all}}\|_F\simeq4.93951 .
  \label{eq:norm}
\end{equation}
Each pilot starts at $\theta_c$ with one group $g$ and $t=0.5$. Denote its next-token distribution by $p_g$ and that of the common model by $p_c$. For development positions $\mathcal D$ and protection positions $\mathcal P$, define
\begin{align}
 G_g &= |\mathcal D|^{-1}\sum_{(u,y)\in\mathcal D}
         [\log p_g(y\mid u)-\log p_c(y\mid u)], \\
 F_g &= |\mathcal P|^{-1}\sum_{u\in\mathcal P}
        \KL\big(p_c(\cdot\mid u)\,\|\,p_g(\cdot\mid u)\big).
\end{align}
The prefix $u$ contains only earlier tokens. Both terms use the full 248,320-way softmax. I use natural logarithms for likelihoods.

\subsection{Geometric penalty and joint fit}
At the position predicting the sentiment word, let $X_g$, $H$, and $Y$ contain one row per training example. They hold the gated input in group $g$, the hidden state after the final residual addition, and the one-hot token target. For $U$ with $m$ rows, write $C_m=I-\mathbf1\mathbf1^\top/m$, $K_U=C_mUU^\top C_m$, and $\widehat K_U=K_U/\|K_U\|_F$ for nonzero $K_U$. Define
\begin{align}
  \delta(U,V)&=\|\widehat K_U-\widehat K_V\|_F, \qquad
  r_g=\frac{\operatorname{tr}(K_{X_g})^2}{\|K_{X_g}\|_F^2},\\
  h_g&=\tfrac12\{\delta(X_g,H)+\delta(X_g,Y)+\delta(H,Y)\},\\
  \ell_g&=\log_2\max(2,r_g),\qquad c_g=h_g\ell_g .
\end{align}
These three points span at most an affine plane. Squared distance equals twice one minus linear centered kernel alignment, $2(1-\mathrm{CKA})$~\cite{cka}. The binary label Gram matrix has rank one after centering. The term $\delta(H,Y)$ is common to all groups, yet contributes differently to the product through $\ell_g$. Participation ratios are sample-dependent estimates~\cite{pr}.

I rank groups by
\begin{equation}
  S_g(\alpha)=\frac{G_g-F_g}{1+\alpha\,c_g/\operatorname{median}_j c_j},
  \qquad \alpha\in\{0,1\}.
  \label{eq:score}
\end{equation}
I refer to $\alpha=0$ as the \emph{baseline} and $\alpha=1$ as the \emph{product}. Both arms include the same unit penalty on $F_g$. I take the four highest positive scores and refit their 512 columns jointly in sorted order. Neither the scores nor their order enter this second fit. In particular, two rules selecting the same set yield the same update at a given scale.

\section{Experimental design at 0.8B}
\paragraph{Task and data.}
I use the GLUE distribution of SST-2~\cite{sst,glue}. I normalize strings by Unicode NFKC, case folding and whitespace collapse, exclude training strings appearing in the public validation set, remove label conflicts and deduplicate. Within each class I sort by salted SHA-256 of the normalized text. The first 128 examples per class form the training set and the next 64 form the development set. I evaluate on all 872 public validation examples. This procedure does not guarantee separation of fragments from the same original review.

Each review is inserted as plain text with the following prompt. No chat template is applied.
\begin{quote}\small\ttfamily
Classify the review. Reply with 'It is positive.' or 'It is negative.'\\
Review: \textit{[review]}\\
Answer:
\end{quote}
The answer begins with a space and consists of \texttt{It is positive.} or \texttt{It is negative.}, followed by \texttt{<|im\_end|>}. I require all five tokens, including termination. I additionally measure four-token exact match without termination and the two-label argmax after supplying the shared stem \texttt{~It is}. The latter diagnoses sentiment discrimination separately from formatting.

\paragraph{Auxiliary data.}
The ridge fit uses 988 zero-target positions from 104 synthetic prompts. A separate set of eight English and eight Japanese sentences gives 127 protection positions for $F_g$. These hand-written texts provide a small reference distribution. The 128 development answers give 640 positions for $G_g$. No evaluation losses enter the fits, rankings or scale selection.

\paragraph{Matching.}
For each rule I evaluate 381 multipliers from 0.100 to 2.000 in increments of 0.005. The primary pair attains the highest training count that both rules can achieve. I break ties by minimizing the absolute development-count gap, then the scale gap, then the sum of scales. A second comparison also requires equal multipliers. I refer to this as the controlled pair. Equal scale fixes the target Frobenius norm of the final increment in Eq.~\eqref{eq:norm}, up to rounding. It does not impose equal losses or equal distance from $\theta_0$.

For a fixed context, each vocabulary logit before division by the final RMS is affine in $t$. The denominator is shared and positive. Intersecting the linear inequalities for the target to beat every competing token gives a scale interval. Intersecting the five intervals tests exact match across the grid. This works because greedy generation matches the answer if and only if every unrestricted argmax on its correct prefix equals the next target. I checked the selected scales with merged FP32 weights. Six conditions, each tested with 40 prompts generated sequentially from the question alone, gave the same 240 exact-match decisions.

\paragraph{Retention.}
The primary language-model outcome is mean negative log likelihood (NLL) and its exponential, perplexity (PPL). I use a processed Penn Treebank test file~\cite{ptb,zaremba}. I hash-order line indices, keep lines of at least 17 Qwen tokens and score the first 16 next-token predictions given true prefixes. I reserve the first 256 eligible lines for a secondary check because they had been used in exploratory work. The next 256 distinct prefixes form the primary sample of 4,096 targets. This is a short-context subword probe, so the scores do not have the scale of conventional word-level PTB results.

I report agreement with the original top prediction even when it was wrong. For a more specific post-hoc measure, let $B$ be the positions where the original model predicted the true next token. Define \emph{retention} by
\begin{equation}
 R(\theta)=\frac{1}{|B|}\sum_{i\in B}
 \mathbf 1\{\arg\max_v p_\theta(v\mid u_i)=y_i\}.
\end{equation}
The KL diagnostic compares the original distribution with the final model, $\KL(p_0\|p_\theta)$, over all vocabulary entries. This differs from the single-group protection term, whose reference is $p_c$. Direct merged evaluation of eight models on the primary sample agreed on all 32,768 top predictions with the computation reusing cached states.

\paragraph{Uncertainty.}
All differences are product minus baseline. Intervals are paired 95\% percentile bootstrap intervals using 5,000 draws over SST examples or PTB lines, recomputing ratios and exponentiating mean losses inside each draw. For WikiText I resample articles. The intervals condition on one training sample and checkpoint. They omit variation from new fits and do not correct for multiple comparisons. The analysis plan was internal. The component, marker, formatting and second-corpus checks were added after inspecting the initial experiment.

\section{Results at 0.8B}
\subsection{The choice of matched pair changes the conclusion}

\begin{table}[htbp]
\centering
\caption{Matched fits. The column $d t$ measures the additional weight norm. Train, Dev and SST are five-token exact-match counts out of 256, 128 and 872. Kept counts originally correct PTB targets out of 977. Lower PPL and KL are better.}
\label{tab:main}
\small\setlength{\tabcolsep}{5.3pt}
\begin{tabular}{llrrrrrrrr}
\toprule
Match & Rule & $t$ & $d t$ & Train & Dev & SST & Kept & PPL & KL\\
\midrule
Highest & Baseline & .835 & 4.124 & 232 & 114 & 756 & 803 & 386.84 & .170\\
count & Product & 1.690 & 8.348 & 232 & 115 & 770 & 597 & 854.68 & .899\\
\midrule
Count & Baseline & .840 & 4.149 & 231 & 114 & 756 & 803 & 388.06 & .172\\
and norm & Product & .840 & 4.149 & 231 & 117 & 769 & 848 & 387.84 & .190\\
\midrule
230 and & Baseline & 1.765 & 8.718 & 230 & 116 & 755 & 581 & 921.48 & .929\\
equal Dev & Product & .740 & 3.655 & 230 & 116 & 770 & 873 & 366.96 & .145\\
\bottomrule
\end{tabular}
\end{table}

The primary sample had 977 originally correct predictions. The original PTB perplexity was 294.88. The common local update alone yielded 294.34. At the primary 232/256 match, the product's PPL exceeded the baseline's by 467.85 [394.90, 556.12] and retention fell by 21.08 percentage points (pp). The tie-break selected an increment 2.02 times as large for the product. This ratio describes the chosen pair, not the smallest steps capable of reaching 232. When matching 230 training and 116 development successes, the baseline instead received the larger increment and performed worse (Table~\ref{tab:main}).

The controlled comparison matches 231/256 at $t=0.840$. The difference in NLL was $-0.00057$ nats [$-0.01291$, $0.01150$]. PPL changed by $-0.22$ [$-4.88$, $4.56$] while KL increased by 0.0178 [0.0075, 0.0274]. Agreement with the original top choice changed from 78.66\% to 78.78\%. Both models scored substantially worse than the original on PPL.

\begin{figure}[htbp]
\centering
\includegraphics[width=.98\linewidth]{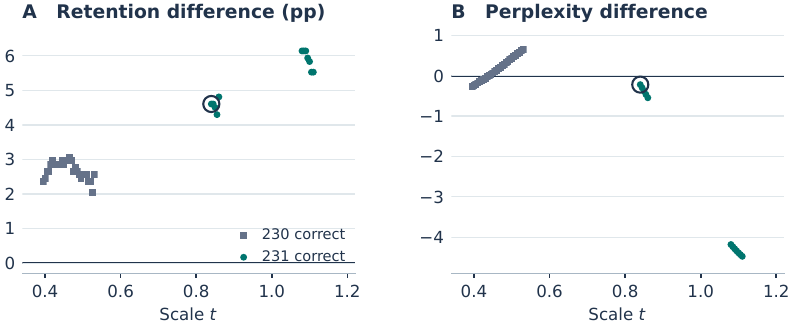}
\caption{All 40 scales with equal nonzero training counts. Positive values favor the product in panel A and negative values favor it in panel B. Circles with an outline mark the controlled pair.}
\label{fig:scales}
\end{figure}

The product preserved 848 of 977 original correct predictions against 803 for the baseline. This apparent gain of 4.61 pp [2.63, 6.69] is the difference between 73 positions retained only by the product and 28 retained only by the baseline. Both recovered 37 original errors. Across the 40 positive, equal-count, equal-scale matches, retention was higher for the product in 40, but PPL was lower in only 21 (Figure~\ref{fig:scales}). These points reuse two fitted directions and the same sample.

\subsection{Which predictions were preserved?}
The processed PTB file contains the literal text \unk{} and standalone \Nmark{}. The tokenizer can split a single marker into multiple prediction targets. Table~\ref{tab:markers} gives the decomposition. I used character offsets to tag target pieces that overlap either marker and left every preceding context unchanged. This partitions the original 4,096 targets, including the 977 positions eligible for retention.

\begin{table}[htbp]
\centering
\caption{Decomposition of the controlled PTB result. The difference column is a count of retained predictions. Marker pieces account for more than the entire aggregate increase.}
\label{tab:markers}
\small\setlength{\tabcolsep}{6pt}
\begin{tabular}{lrrrrrrr}
\toprule
& & & \multicolumn{2}{c}{Retained} & & \multicolumn{2}{c}{PPL}\\
\cmidrule(lr){4-5}\cmidrule(lr){7-8}
Targets & Total & Eligible & Base rule & Product & Diff. & Base rule & Product\\
\midrule
\unk{} pieces & 673 & 284 & 177 & 234 & $+57$ & 364.51 & 284.11\\
\Nmark{} pieces & 104 & 21 & 19 & 19 & 0 & 1599.68 & 1709.08\\
Remaining & 3319 & 672 & 607 & 595 & $-12$ & 375.95 & 394.34\\
\midrule
All & 4096 & 977 & 803 & 848 & $+45$ & 388.06 & 387.84\\
\bottomrule
\end{tabular}
\end{table}

After removing marker targets, retention changed from 90.33\% to 88.54\%, a difference of $-1.79$ pp [$-3.64$, $0.00$]. The PPL difference was $+18.39$ [13.43, 24.34]. In the earlier 256-line sample, the corresponding retention difference was $+1.24$ pp [$-0.56$, 3.06] and the PPL difference was $+17.39$ [12.33, 23.37]. Only 26 of the 40 scales still favored the product on primary-sample retention after masking. Restricting further to the 67 primary lines with no marker targets gave a PPL difference of $+1.66$ [$-1.44$, 5.63]. Target masking alone cannot eliminate effects from earlier context or from the kinds of lines that contain these markers.

\begin{figure}[htbp]
\centering
\includegraphics[width=.98\linewidth]{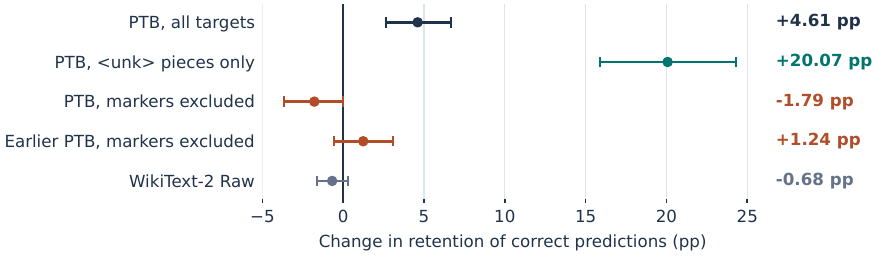}
\caption{Retention at the controlled match, product minus baseline. Intervals use paired resampling. The first three rows overlap because they are computed from the same PTB lines. The marker-excluded rows omit targets overlapping either \unk{} or \Nmark{}.}
\label{fig:composition}
\end{figure}

\paragraph{A second corpus.}
I applied the already selected models to WikiText-2 Raw~\cite{wiki}. Using a separate deterministic hash order, I selected 256 distinct 17-token prefixes from non-heading test lines without \unk{}, representing 51 articles. I retained 1,071 versus 1,063 of 1,173 originally correct predictions at the controlled match. The difference was $-0.68$ pp [$-1.61$, $0.30$]. PPL rose from 109.53 for the original model to 120.43 for the baseline and 125.06 for the product, a paired difference of $+4.63$ [3.10, 6.50]. At the primary match, baseline and product PPL were 120.29 and 214.97. Figure~\ref{fig:composition} summarizes the checks. This check offers no evidence that the aggregate PTB retention gain generalizes to these prefixes.

\subsection{Formatting versus label discrimination}
At the controlled match, the SST-2 exact-match rates were 86.70\% and 88.19\%. The product fixed 29 baseline errors and introduced 16, a net gain of 13 out of 872, or 1.49 pp [0.00, 2.98]. Table~\ref{tab:format} shows why this result should not be interpreted as learning sentiment from scratch. The original model already answered 744 two-label probes correctly when supplied with the shared stem. It never matched the full five-token sequence under this plain prompt. The common pass improved four-token compliance but reduced accuracy on the two-label probe. The final fit changes both behaviors.

\begin{table}[htbp]
\centering
\caption{SST-2 validation counts out of 872. The probe compares just the positive and negative token logits after the common stem. EM4 and EM5 use unrestricted greedy predictions.}
\label{tab:format}
\small
\begin{tabular}{lrrr}
\toprule
Model & Two-label probe & EM4 & EM5\\
\midrule
Original & 744 & 136 & 0\\
Common local pass & 715 & 697 & 0\\
Baseline at $t=.840$ & 756 & 756 & 756\\
Product at $t=.840$ & 769 & 769 & 769\\
\bottomrule
\end{tabular}
\end{table}

\section{What does the geometric term contribute?}
At the four-group budget the product replaces group 3 with group 21. Their unpenalized scores are 0.867 and 0.555, respectively. Group 21 has a participation ratio of 1.29, below the clip at two. Its normalized cost is 0.258 compared with 1.184 for group 3. After the penalty, their scores are 0.441 and 0.397, respectively, in favor of group 21.

I repeated selection with the median recalculated for each cost. Table~\ref{tab:components} shows that the clipped log participation term alone induces the same update as the full product. The half-perimeter alone induces the baseline update. The same equivalences held when I drew five subsets of 64 development examples and 64 protection positions without replacement within each draw. These reuse the same pilot logits. They are not independent training replicates.

\begin{table}[htbp]
\centering
\caption{Component ablation with four groups and $t=.840$. Order is by score before refitting. Identical column sets give identical metrics.}
\label{tab:components}
\small
\begin{tabular}{llrrr}
\toprule
Cost & Ranked group IDs & SST correct & PTB kept & PTB PPL\\
\midrule
None & 1, 2, 3, 0 & 756 & 803 & 388.06\\
Half-perimeter $h_g$ & 1, 2, 0, 3 & 756 & 803 & 388.06\\
Clipped log participation $\ell_g$ & 0, 1, 21, 2 & 769 & 848 & 387.84\\
Product $h_g\ell_g$ & 1, 0, 21, 2 & 769 & 848 & 387.84\\
\bottomrule
\end{tabular}
\end{table}

\paragraph{Sensitivity to the budget.}
As a post-hoc test, I held $t=.840$ fixed and evaluated all four rules for every budget from one through 28 groups. The 112 choices required 82 distinct joint fits. The product and clipped log participation chose different sets at nine budgets (Appendix Table~\ref{tab:budgets}). Among these nine, the product achieved more SST exact matches in four, fewer in two, and the same number in three. The counts on the training set can differ across these comparisons.

With all 28 groups there is no selection. The fit achieved 240 training and 773 validation successes with PTB PPL 326.22 and 922 retained predictions. This wider fit outperformed both highlighted four-group models on these measures at the same increment norm. The smaller budget reduces the number of columns touched in the last step but may concentrate the disturbance on a few features. No optimal budget can be selected from this exploratory test without fresh evaluation data.

\section{Scaling the experiment to 2B, 4B and 9B}
\label{sec:extension}

I ran the same two stages on three larger Qwen3.5 checkpoints~\cite{qwenlarge}.
All text blocks contributed to the common update, with 320, 426 and 427
parameter tensors at 2B, 4B and 9B, respectively. I converted the original
BF16 weights to FP32 one layer at a time. At 9B the input embedding and
output matrix are untied. I applied the embedding rule to each separately
and used the output rows in the final fit. I retained four groups of 128
columns from 48, 72 and 96 candidates, respectively. The all-column norms
$d$ in Eq.~\eqref{eq:norm} were 3.613, 1.814 and 0.796.

\subsection{Changes to the protocol}

I used a single common split across the three sizes. In each sentiment class,
the first 256 examples in hash order entered training and the next 96 entered
development. This gives 512 training answers (2,560 token targets) and
192 development answers. The larger training set includes the original 0.8B
development examples. All evaluations of adapted models reuse the 872 public
SST-2 validation items. These changes and the different corpus samples below
limit inference about the effect of model size alone.

\paragraph{Exploratory scale extension.}
With the original ceiling $t=2$, the highest common training count at 2B was
only 8/512. After observing this result and before scoring the larger models
on the evaluation sets, I added a search rule. If a comparison could not
match at least 410 correct training answers within the original grid, I
extended its upper limit to 16 at the same spacing of 0.005. I kept the
original tie-breaks. For the equal-scale comparison alone, if no such match
existed, I minimized the count gap where both counts reached 410, then
maximized the smaller count, minimized the development gap and took the
smallest scale. This fallback was needed for 9B group selection. The primary
comparison still matches training counts exactly.

\paragraph{Language modeling.}
I scored 16 next tokens per prefix on WikiText-2 Raw~\cite{wiki} and
AG News~\cite{agnews} test text. I excluded the 256 WikiText prefixes
used earlier and sampled news rows equally across the four categories
without giving category labels to the model. I removed duplicate 17-token
prefixes and lines with \unk{}. Each smaller sample was nested in the
corresponding larger one. To limit the cost of evaluating the original
models, I measured $R$ on a subset of the prefixes used for NLL
(Table~\ref{tab:extent}). The paired 95\% percentile intervals use 10,000
draws of WikiText articles, news rows or SST examples. They condition on
the fitted models and omit multiplicity corrections.

\begin{table}[htbp]
\centering
\caption{Samples per corpus at each size. The last two columns count positions
where the original model was correct, the denominators of $R$.}
\label{tab:extent}
\small
\begin{tabular}{lrrrrr}
\toprule
Size & NLL prefixes & $R$ prefixes & Wiki articles (NLL/$R$) & Wiki eligible & News eligible\\
\midrule
2B & 1,664 & 512 & 62/59 & 2,564 & 2,076\\
4B &   512 & 256 & 59/54 & 1,333 & 1,214\\
9B &   256 & 128 & 54/45 &   714 &   671\\
\bottomrule
\end{tabular}
\end{table}

\subsection{Which effects persist across sizes?}

\paragraph{Answers and formatting.}
The common pass alone produced zero five-token matches at all three
sizes. The final fit produced 764 to 831 matches in the primary comparisons
(Table~\ref{tab:scalefits}). I evaluated both answer branches, taking the
unrestricted vocabulary argmax at every visited prefix and stopping on
departure from the two paths. On a fixed random subset of 128 reviews,
all original models began every answer with two newlines. A post-hoc check
accepted this prefix and scored through the period. The original models
then answered 0, 2 and 121 items correctly at 2B, 4B and 9B. A
\texttt{<think>} tag followed the newlines on 128, 126 and 3 items,
respectively. I did not evaluate answers after reasoning. At 9B, 125
outputs followed a sentence of either polarity with \texttt{<|endoftext|>}
in place of the requested terminator. On the same items the original
two-label counts were 104, 121 and 122. The equal-scale baseline/product
counts were 118/117, 121/121 and 122/122. In particular, 9B had little room
for a gain in sentiment discrimination despite the large change in exact match.

\begin{table}[htbp]
\centering
\caption{Group selection at larger sizes. Pairs give baseline/product values.
Train and SST count exact answers out of 512 and 872. Differences in $R$
are product minus baseline in percentage points. The 4B primary pair also
matches scale. At 9B the equal-scale row misses the training match by one.}
\label{tab:scalefits}
\small\setlength{\tabcolsep}{4.5pt}
\begin{tabular}{llrrrrr}
\toprule
Size & Match & $t$ & Train & SST & $\Delta R$ Wiki & $\Delta R$ News\\
\midrule
2B & Primary & 5.570/3.150 & 465/465 & 764/787 & $+5.30$ & $+6.60$\\
   & Equal scale & 2.895/2.895 & 461/461 & 768/782 & $-0.23$ & $-1.59$\\
4B & Both & 1.325/1.325 & 477/477 & 820/821 & $-0.15$ & $+0.41$\\
9B & Primary & 13.195/13.055 & 484/484 & 831/831 & $+0.70$ & $+1.19$\\
   & Equal scale & 13.195/13.195 & 484/485 & 831/831 & $+0.70$ & $+1.19$\\
\bottomrule
\end{tabular}
\end{table}

\begin{table}[htbp]
\centering
\caption{Paired differences in mean NLL (nats per token) with 95\% intervals.
Selection compares the product with the baseline. Protection compares
weighted with uniform constraints at equal training count and scale.
Negative differences favor the product or weighted constraints.}
\label{tab:scaleloss}
\footnotesize\setlength{\tabcolsep}{5pt}
\begin{tabular}{llrr}
\toprule
Experiment & Size and match & WikiText-2 Raw & AG News\\
\midrule
Selection & 2B primary & $-0.1350\,[-0.1653,-0.1104]$ & $-0.1439\,[-0.1561,-0.1314]$\\
& 2B equal scale & $+0.0028\,[-0.0062,+0.0122]$ & $+0.0353\,[+0.0291,+0.0418]$\\
& 4B both & $+0.0102\,[+0.0068,+0.0135]$ & $+0.0180\,[+0.0146,+0.0214]$\\
& 9B primary & $-0.0103\,[-0.0173,-0.0032]$ & $-0.0149\,[-0.0222,-0.0077]$\\
& 9B equal scale & $-0.0101\,[-0.0171,-0.0029]$ & $-0.0143\,[-0.0216,-0.0071]$\\
\midrule
Protection & 2B both & $-0.0023\,[-0.0040,-0.0008]$ & $-0.0045\,[-0.0056,-0.0035]$\\
& 4B both & $+0.0008\,[-0.0003,+0.0020]$ & $+0.0013\,[+0.0002,+0.0025]$\\
& 9B both & $-0.0007\,[-0.0031,+0.0017]$ & $-0.0007\,[-0.0037,+0.0028]$\\
\bottomrule
\end{tabular}
\end{table}

\paragraph{Retention and loss.}
At 2B the primary comparison favored the product on both corpora. At equal
scale its news retention fell by 1.59 pp $[-2.84,-0.34]$ relative to the
baseline. At 4B both retention intervals included zero and the product had
higher NLL on both corpora (Table~\ref{tab:scaleloss}). At 9B the product
lowered NLL under both matches. It preserved five additional WikiText
predictions and eight additional news predictions, with retention differences
of $+0.70$ pp $[-0.58,+1.85]$ and $+1.19$ pp $[0.00,+2.41]$.
On the subset scored by the original model, even the 9B primary product
had higher PPL than the original, 58.61 versus 58.37 on WikiText and
86.94 versus 85.00 on news.

\begin{figure}[htbp]
\centering
\includegraphics[width=.975\linewidth]{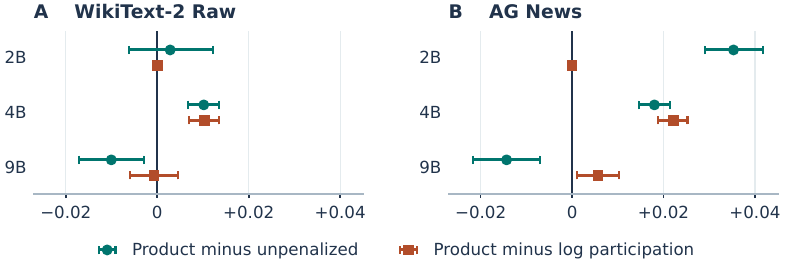}
\caption{Effect of the choice of control on mean NLL at fixed scale, in nats per token. Points to the left of zero favor the product. Bars show paired 95\% intervals. The 2B product and participation fits coincide. At 4B and 9B their training counts differ by one.}
\label{fig:larger}
\end{figure}

\paragraph{Isolating the half-perimeter.}
At 2B the clipped log participation term alone selected the same four groups
as the product. At 4B and 9B the sets overlapped in three groups (Figure~\ref{fig:larger}). With
$t$ fixed to each equal-scale value, replacing $\ell_g$ by $h_g\ell_g$
increased news NLL by 0.0221 $[0.0188,0.0252]$ at 4B and 0.0057
$[0.0011,0.0103]$ at 9B. The product gained one training match at each
size. Thus the favorable comparison with the unpenalized 9B rule does
not isolate a benefit from the half-perimeter.

\subsection{Weighting protection examples}
\label{sec:protection}

As an alternative use of the geometry, I fixed the baseline's columns
$J$ and added $4\sum_{i=1}^{64} w_i\|V_i B^\top\|_F^2$ to the restricted
ridge objective in Appendix~\ref{app:implementation}. Each $V_i$ holds
16 rows of selected inputs from one auxiliary text. I took one passage
from each of 32 WikiText validation articles and eight training rows per
AG News class. These passages share the evaluation domains but use
separate splits. I computed the same cost $c_i=h_i\ell_i$ across the
16 positions, using $V_i$, the residual states and the six answer-token
logits of $\theta_c$ as the three sites. The participation ratio comes
from $V_i$. For $z_i$ equal to the standardized $\log c_i$ across
passages, I set $w_i\propto\exp(\operatorname{clip}(-z_i,-1.5,1.5))$
with mean one. This gives greater protection to low-cost passages. The
control used $w_i=1$.

At equal scale and training count, uniform and weighted constraints gave
750/756, 820/820 and 831/831 validation matches at 2B, 4B and 9B,
respectively. The corresponding $(t,\mathrm{Train})$ pairs were
$(1.940,450)$, $(1.680,473)$ and $(13.740,481)$. All six retention
intervals included zero. The NLL reduction on both corpora at 2B did
not persist at 4B or resolve clearly at 9B. At 2B, comparing the product
weights to weights derived from $\ell_i$ alone gave NLL differences
of $-0.0003$ $[-0.0017,+0.0009]$ on WikiText and $+0.0002$
$[-0.0005,+0.0009]$ on news.

The extra passages themselves sometimes helped. At 4B with $t=1.180$
and 472 training matches, adding uniform protection raised validation
matches from 783 to 820 and news retention by 1.57 pp $[0.65,2.56]$.
At 2B with 451 training matches but different scales (2.505 and 1.990),
validation matches fell from 764 to 749. The value of in-domain protection
and the incremental value of geometric weighting require separate controls.

\section{Can geometry help when the selected columns stay fixed?}
\label{sec:followup}

At 0.8B, removing the half-perimeter from the four-group cost left exactly
the same columns (Table~\ref{tab:components}). I therefore tested a use
of geometry that can change the fit even with the columns held fixed.
I reused the common local update $\theta_c$, training examples and
regression targets from the original 0.8B experiment. I refitted only the
increment to the final MLP down-projection. Each comparison uses the same
parameterization and the same increment norm on both sides.

\subsection{Three ways to apply the score}

\paragraph{A. Weight the protection passages.}
I retained the four groups chosen without a geometric cost and applied
the 64-passage procedure from Section~\ref{sec:protection}. The control
sets $c_i=\ell_i$ and the treatment sets $c_i=h_i\ell_i$. I repeated
log transformation, standardization, clipping and normalization for each
rule. The contrast measures the effect of changing the weighting rule,
including its normalization.

\paragraph{B. Penalize groups of columns.}
I used all 28 groups and replaced the squared norm of the regression
factor in Appendix~\ref{app:implementation} with
$\sum_j p_j\|B_{:j}\|_2^2$. For each group I standardized $\log c_g$
over groups to obtain $z_g$, set the penalty on each of its 128 columns
proportional to $\exp(\operatorname{clip}(z_g,-1.5,1.5))$ and normalized
the mean penalty to one. I compared $\ell_g$ with $h_g\ell_g$ using
the positions predicting the sentiment word.

\paragraph{C. Penalize individual columns.}
I computed $h_j$ from each input column, the common hidden states and
the six-class targets on 1,280 training and 988 auxiliary positions,
with zero target rows on the latter. A nonconstant single column has
participation ratio one. I compared uniform penalties with
$p_j\propto\exp(3(q_j-1/2))$, where $q_j$ is the fractional rank of
$h_j$ using midpoints of the 3,584 rank intervals. The mean penalty is
one. The hidden-to-target distance is common to all columns, so only
two distances affect this ordering.

\paragraph{Matching and evaluation.}
I recorded a local plan before comparing these fits on the new text
windows. I knew the original findings. On the original grid, I maximized
the common training count at equal scale, then minimized the development
count gap and finally the scale. The best common count for A was below 230,
so I used the planned fallback threshold of 205. I never used
the 872 validation answers to choose the scale. On a subset of 32 of
these reviews, direct greedy generation for eight conditions agreed with
all 256 exact-match decisions from the cached calculation.

For each corpus I scored 16 next tokens per window. The first panel
used 512 windows each from AG News, WikiText-2 Raw and PTB (24,576
targets). I took the next 512 balanced news rows after skipping 1,664.
I reset the context at token 18 of WikiText paragraphs and used tokens
18--34, excluding repeated prefixes. These windows cover 61 articles,
some also used in the earlier study. I excluded the previous 512 PTB
lines and all lines containing \unk{}. The marker \Nmark{} could remain.

\begin{table}[tbp]
\centering
\caption{Three planned 0.8B comparisons. Each pair shows control then
treatment. Train is common to both. Dev and SST count exact answers out
of 128 and 872. Differences are treatment minus control, averaged equally
across corpora. Lower NLL and higher retention $R$ are better. NLL
intervals control for three comparisons.}
\label{tab:weighted}
\small
\setlength{\tabcolsep}{4pt}
\begin{tabular}{@{}lrrrrrr@{}}
\toprule
Rule & $t$ & Train & Dev & SST & $\Delta$NLL [98.33\% interval] & $\Delta R$ (pp)\\
\midrule
A & .435 & 226 & 111/111 & 758/755 & $-.00162\;[-.00237,-.00090]$ & $+.157$\\
B & 1.895 & 244 & 114/114 & 771/775 & $+.02527\;[+.02325,+.02730]$ & $-.895$\\
C & .480 & 237 & 115/113 & 770/757 & $-.01790\;[-.01938,-.01647]$ & $+1.063$\\
\bottomrule
\end{tabular}
\end{table}

The primary outcome was the equal-corpus mean NLL difference. I used
10,000 paired bootstrap draws, resampling articles for WikiText and
rows for news and PTB, independently across corpora. I recomputed $R$
within each corpus before averaging. I applied a two-sided Bonferroni
correction to the three primary NLL contrasts. All other follow-up
intervals are nominal 95\% intervals conditional on the fits. For SST
I resampled reviews and required the lower bound of the difference
to exceed $-1$ pp to rule out a loss of that size under this procedure.

\subsection{A small loss reduction with passage weighting}

In A, mean NLL fell from 5.41167 to 5.41004 nats per token
(Table~\ref{tab:weighted}). Both exceed the original model's 5.39822.
The product gained two and lost five exact SST answers, a change of
$-0.344$ pp $[-0.917,+0.229]$. The lower bound narrowly cleared the
margin, with just seven discordant answers. The product kept 5,239
of 5,404 originally correct predictions versus 5,230 for the control.
The equal-corpus change in $R$ was $+0.157$ pp $[-0.011,+0.324]$.
The largest NLL reduction came from PTB, which supplied no protection
passages (Table~\ref{tab:guardpanels}).

\begin{table}[htbp]
\centering
\caption{The same fitted 0.8B passage weights on two sets of windows.
The half-perimeter is added to the participation rule. Corpus averages
give each corpus equal weight. The two panels reuse the fitted models.}
\label{tab:guardpanels}
\small
\setlength{\tabcolsep}{6pt}
\begin{tabular}{@{}llrrr@{}}
\toprule
Panel & Corpus & Targets & $\Delta$NLL [95\% interval] & $\Delta R$ (pp)\\
\midrule
First & AG News & 8,192 & $-.00099\;[-.00186,-.00014]$ & $-.057$\\
 & WikiText & 8,192 & $+.00012\;[-.00113,+.00137]$ & $+.410$\\
 & PTB & 8,192 & $-.00400\;[-.00494,-.00303]$ & $+.118$\\
 & Mean & 24,576 & $-.00162\;[-.00221,-.00102]$ & $+.157$\\
\midrule
Second & AG News & 8,192 & $-.00133\;[-.00217,-.00051]$ & $-.176$\\
 & WikiText & 8,016 & $-.00022\;[-.00110,+.00063]$ & $+.133$\\
 & Mean & 16,208 & $-.00078\;[-.00138,-.00018]$ & $-.021$\\
\bottomrule
\end{tabular}
\end{table}

After seeing the first panel, I fixed a second evaluation on another
512 balanced news rows and 501 WikiText validation windows from 28
articles, excluding all 32 articles used for protection. Without refitting,
the mean NLL fell from 5.26566 to 5.26489, compared with 5.25495 before
adaptation. The change in $R$ was $-0.021$ pp $[-0.233,+0.188]$.
News loss decreased on both panels. Both WikiText intervals included zero.

\paragraph{Does the assignment of weights matter?}
I held each passage's $\ell_i$ fixed and shuffled $h_i$ within each
source corpus, recomputing the weights. On the first panel, the actual
pairing had lower mean NLL than 17 of 19 shuffles, including all five
that matched both training and development counts. In a separate check
I refitted A with five overlapping subsamples of 48 protection passages
(24 per corpus). Three lowered mean NLL on the second panel. The only
subsample matching both counts gave an increase of 0.00044 (Appendix~\ref{app:passages}). These
post-hoc checks do not establish a unique role for the half-perimeter.

\subsection{Other penalties and larger checkpoints}
The group penalty in B raised NLL on all three corpora. The column
penalty in C improved $R$ but lost 13 validation answers, a change of
$-1.49$ pp $[-2.29,-0.69]$. Using the input-to-label distance alone
gave 0.00098 lower NLL than C at the same scale. At the original scale
$t=.840$, the respective mean NLL differences for A, B and C were
$-0.00323$, $+0.00510$ and $-0.04155$. The two C fits at that scale
differed by two training answers.

An exploratory comparison on the second panel used the group penalty
from B with $h_g$ alone versus a uniform penalty. I required identical
training and development counts and maximized them in that order,
breaking ties by smaller scale. At $t=1.015$ both fits matched 241
training and 114 development answers. Mean NLL fell by 0.04703 and
$R$ rose by 1.91 pp $[1.32,2.53]$. SST fell from 775 to 771 matches
($-0.46$ pp $[-1.15,+0.11]$). Of 19 random permutations of the same
group penalties, 15 had lower NLL than the geometric assignment.
Training counts varied across permutations. A comparison against a
uniform penalty alone can therefore overstate the evidence for geometry.

\paragraph{Exploratory reanalysis of larger models.}
I reanalyzed the stored predictions from Section~\ref{sec:extension}.
For protection weighting, the product lowered NLL relative to $\ell_i$
alone in five of six size--corpus pairs. The equal-weight mean difference
was $-0.000465$. I also examined the mean positive part of token loss
increases, $D=\avg_i\max(0,L_i(\theta)-L_i(\theta_0))$, where $L_i$
is true-token NLL. At 9B both rules matched 481 training, 182 development
and 831 validation answers. On the 2,048 WikiText targets in 45 articles
also scored by the original model, $D$ fell from 0.05050 to 0.04824
($4.48\%$). The difference was $-0.00226$ $[-0.00323,-0.00120]$.
The corresponding news interval included zero. Neither corpus gained
retained correct predictions at 9B.

I used approximate two-sided cluster $t$ tests and Holm adjustment over
84 original contrasts and 180 additional diagnostics. The adjusted
$p$-value was 0.018 for the 9B WikiText $D$ comparison and 1.00 for
the six-pair mean NLL comparison. Appendix~\ref{app:implementation} details the tests. The choice of $D$ was retrospective.
The adjustment covers the enumerated tests only. $D$ includes positions
where the original prediction was wrong, so its relative reduction
cannot be interpreted as a percentage gain in retention.

\section{Does triangle area help preserve a frozen classifier?}
\label{sec:sequential}
A permutation of answer columns preserves the Gram matrix of the scores
even when it reverses the predicted class. To make this distinction
measurable, I paired a geometric target with two signed score differences
and tested how much the geometric term contributed at fixed storage.
I used a separate sequential learning protocol at 0.8B. The letters A--G
in this section identify sets of targets, independent of the penalties in
Section~\ref{sec:followup}.

\subsection{A three-value memory}
\paragraph{Tasks and sequences.}
I asked for one answer code after a prompt containing up to 14 tokens
of a review, news item or question. I used SST-2 sentiment (S, two codes),
AG News topic (N, four codes) and four TREC answer types
(Q, description, human, location and number)~\cite{sst,glue,agnews,trec}.
Each of three disjoint draws provided 64 training examples per task.
I crossed these draws with the orders SNQ, NQS and QSN. All seven methods
started from the same first-task checkpoint within each of the nine paths.
I reused the five earlier fits per path (A--E) and trained two more
(F and G) per path, for 63 evaluations with shared test items.

\paragraph{Signed targets.}
At each layer I applied the frozen final normalization and vocabulary
projection to the hidden state at the last prompt position. Write $z_j$
for the resulting logit of token $j$, $L$ for the set of legal code tokens,
and $y\in L$ for the correct code. I tracked
\[
 m=z_y-\max_{j\in L\setminus\{y\}} z_j,
 \qquad
 u=\max_{j\in L} z_j-\max_{j\notin L} z_j .
\]
A positive $m$ means the gold code outscores every legal rival. A positive $u$ means a legal answer beats every token outside $L$. For an eight-position window ending at the prompt
boundary, let $V$, $H$ and $Z$ contain the inputs to the MLP down
projection, the block outputs and their four code logits, respectively.
I used all four columns of $Z$ even for the binary task. For each matrix
$X$ I formed a centered Gram matrix $K_X=JXX^\top J$ with
$J=I-\mathbf{1}\mathbf{1}^\top/8$ and divided it by its Frobenius norm
when nonzero. The three pairwise Frobenius distances $a,b,c$ between
these normalized matrices give
\[
 s=(a+b+c)/2,\qquad S_\triangle=\sqrt{\max\{0,s(s-a)(s-b)(s-c)\}} .
\]
F stores $(m,S_\triangle,u)$ and G stores $(m,z_y,u)$. This comparison
exchanges an eight-position statistic for a one-position score while
holding the two margins fixed as targets. A column swap can change $m$
and preserve both $S_\triangle$ and $u$.

\paragraph{Accounting.}
I replayed 32 inputs from the first task at stage two and 16 from each
earlier task at stage three. Each input had three FP32 targets per block,
or $32\times24\times3\times4=9{,}216$ bytes in total. For F and G the first
float stored $k_y+1/2+\arctan(m/4)/\pi$ with zero-based class index $k_y$.
Decoding recovered every class and incurred a maximum absolute margin
error below $7.4\times10^{-5}$. This gives F and G access to old labels
within the same byte count as A--E. The count excludes input IDs, shared
bases, weights, temporary activations and current-task targets.

\paragraph{Local correction.}
I changed only the MLP down projection in each of 24 blocks.
For blocks 1--23 I fit a local ridge update toward centered class
directions. In block 24 I interpolated the last-position hidden states
of a single-task model on 64 training and 48 unlabeled calibration inputs.
After each proposed update I sought a correction in the span of four
code directions, three random axes and three principal axes estimated
from 128 WikiText inputs. I projected replay features onto the null
space of the 112 current input rows to leave their local predictions
unchanged. I linearized the targets locally, using analytic derivatives
for active scores and centered differences for geometry. I normalized
each Jacobian row and its residual by the same row norm, solved a ridge
system with penalty 0.012, and accepted the first step that reduced the
scaled residual over seven successive scales from 1 to $1/64$.
The correction could use at most 3\% of the proposal's Frobenius norm
in blocks 1--23 and 0.3\% in block 24. I propagated the changed states
forward without differentiating through any decoder block.

\subsection{Acquisition and first-task retention}
\paragraph{Evaluation.}
I measured accuracy on 128 held-out examples immediately after each of
tasks two and three. I scored the highest logit over the full vocabulary
and over the legal codes. For each method pair I required both paired
90\% intervals to lie within $\pm1$ percentage point (pp). All 21 pairs
passed in both scoring modes. F and G agreed on correctness in every
one of the $9\times2\times128=2{,}304$ evaluations in each mode.

For each path I fit a linear ridge classifier at layers 8, 16 and 23 on
128 first-task examples after stage one. I froze each classifier and its
preprocessing. The classifiers had no role in adaptation. Among a separate
192 first-task examples, I measured the fraction of initially correct
classifications still correct after stage three. I averaged these conditional
rates equally over the 27 path--layer combinations. Mean probe accuracy was 72.49\% after stage one. After stage three it was
48.57\% for F and 48.59\% for G.

\begin{table}[htbp]
\centering\small
\caption{Three targets per input and layer at 0.8B. The first two numeric
columns give immediate accuracy on later tasks (\%). The last two give
first-task retention (\%) for frozen classifiers and for the model's
full-vocabulary prediction. Each readout uses its own initial correct set.}
\label{tab:sequential}
\vspace{4pt}
\setlength{\tabcolsep}{5pt}
\begin{tabular}{@{}llrrrr@{}}
\toprule
 & & \multicolumn{2}{c}{Acquisition} & \multicolumn{2}{c}{Retention}\\
\cmidrule(lr){3-4}\cmidrule(l){5-6}
 & Stored values & Full & Legal & Probe & Model\\
\midrule
A & Random projections & 51.22 & 59.77 & 55.49 & 43.19\\
B & Principal components & 51.22 & 59.72 & 55.62 & 42.99\\
C & Three code logits relative to code A & 51.17 & 59.85 & 56.79 & 41.75\\
D & Triangle edges $a,b,c$ & 51.43 & 59.98 & 55.69 & 43.63\\
E & $s$, $S_\triangle$, hidden participation ratio & 51.35 & 59.81 & 55.71 & 43.56\\
F & $m$, $S_\triangle$, $u$ & 51.26 & 59.90 & 56.24 & 42.25\\
G & $m$, $z_y$, $u$ & 51.26 & 59.90 & 56.29 & 42.26\\
\bottomrule
\end{tabular}
\end{table}

\paragraph{Paired contrasts.}
Before fitting F and G I specified four comparisons for probe retention.
I resampled the three training draws as shared blocks and the evaluation
items within task and class, preserving pairings across methods and layers.
I kept the tasks, orders and fitted probes fixed. I used 10,000 bootstrap
replicates and two-sided 98.75\% percentile intervals with a Bonferroni
adjustment for the four comparisons. With only three training draws and reused evaluation examples, these
intervals give limited evidence about new tasks or training samples.

F minus G was $-0.05$ pp $[-0.34,+0.30]$ (Table~\ref{tab:sequential}).
Of 3,758 initially correct decisions counting repeated items across
paths and layers, four survived only under F and six only under G.
F minus D was $+0.54$ pp $[-0.23,+1.33]$ and F minus E was
$+0.53$ pp $[-0.22,+1.27]$. Only F minus C excluded zero,
at $-0.56$ pp $[-1.29,-0.06]$. C preserves every pairwise code difference,
whereas $m$ tracks only the strongest rival. C led on probe retention,
while D led on model retention.

\paragraph{How much did the updates change?}
All 864 local corrections across F and G reached their norm limits within 0.01\%.
The final weight changes differed in all 216 paired blocks. Averaging
over paths, $\|\Delta_F-\Delta_G\|_F/\|\Delta_F\|_F$ was 0.94\%.
These small differences leave little evidence for a benefit from
spending the third value on area under the tested limits.

\section{Which failures can geometry detect?}
\label{sec:signal}
A frozen classifier can lose a correct prediction even when the language
model keeps giving the same answer. I tested whether a change in the
relation between an input and a set of class centroids helps identify
such failures. I also tested a separate use of the original within-text
triangle for selecting a task-specific model.

\paragraph{New evaluation panel.}
I held the nine paths in Section~\ref{sec:sequential} fixed. For each
task I drew 256 further examples, balanced by class, from the public
training pool. I retained 5--14 body tokens per input and excluded overlaps
with the earlier study by normalized text and token prefix. This gave
768 distinct inputs. Evaluating them at several layers and with different
training draws creates repeated decisions. I ran each first-task model
and the corresponding final F and G models on the new inputs. The
acquisition check still uses the original 2,304 decisions per scoring mode.

After exploration on the earlier data, I recorded two primary comparisons
locally before examining the new results. I compared a half-perimeter
with centroid cosine displacement for detecting probe failures under G,
and the product score with log participation for task identification.
I used the paired resampling scheme of Section~\ref{sec:sequential} and
10,000 replicates. I report two-sided 97.5\% percentile intervals to
account for these two comparisons. The plans were not externally
registered. The other comparisons in this section are exploratory, with
descriptive intervals at the same level.

\subsection{A triangle anchored by class centroids}
At a fixed layer, I RMS-normalized each last-position hidden vector.
I subtracted the support mean $\mu$ and normalized each class centroid
to unit length after centering. Let $C$ contain the resulting $k$ rows,
where $k$ is two or four. I used the original 128 labeled support
examples and fixed $C$ and $\mu$ throughout the sequence. Let $x_0,x_1$
be a query's RMS-normalized vectors at stages one and three and
$v_i=(x_i-\mu)/\|x_i-\mu\|_2$. With the normalized centered Gram map
from Section~3, I formed
\[
 A=\widehat K_{[C\,;\,v_0^\top]},\qquad
 B=\widehat K_{[C\,;\,v_1^\top]},\qquad
 T_j=\widehat K_{[I_k\,;\,e_j^\top]} .
\]
Brackets here stack rows. Each $T_j$ is an ideal configuration where the
query coincides with one of $k$ orthogonal class directions. I chose
$T$ to minimize $\|A-T_j\|_F$ and computed
\begin{equation}
 d=\|A-B\|_F,\quad r=\|A-T\|_F,\quad t=\|B-T\|_F,\qquad
 s_c=(d+r+t)/2 .
 \label{eq:anchored}
\end{equation}
The points in Eq.~\eqref{eq:anchored} compare two states of an input
with one template. The training target in F uses three views of eight
positions within a single state.

The centered class means are linearly dependent. For an orthonormal
basis $U$ of their span, $U^\top v_0$ therefore needs at most three
coordinates. Together with $C$ and $\|v_0\|_2=1$ these determine every
entry of the uncentered Gram matrix, including $Cv_0$. I recovered $s_c$
from FP32 coordinates to within $2.0\times10^{-8}$ on this panel.
The shared mean, basis, centroids and input identifiers cost extra.

\paragraph{Effect of changing the training target.}
Replacing the logit with area reduced mean $d$ by 0.25\% relative to G
(Table~\ref{tab:newpanel}). The mean change had the same sign for all
three tasks. For probe retention, nine of 5,012 initially correct
decisions survived only under F and four only under G. The interval
for retention includes zero. This comparison changes both the inclusion
of area and the omission of the correct-code logit.

\begin{table}[htbp]
\centering\small
\caption{Re-evaluation of the same trained models on fresh first-task
inputs. Distances use all inputs. Retention conditions on each readout's
own initial successes. Differences in retention are in percentage points.}
\label{tab:newpanel}
\vspace{3pt}
\begin{tabular}{@{}lrrrc@{}}
\toprule
Measure & F (area) & G (logit) & F minus G & 97.5\% interval\\
\midrule
Gram displacement $d$ & 0.268395 & 0.269063 & $-0.000667$ & $[-0.001480,-0.000107]$\\
Centroid cosine shift & 0.554568 & 0.556024 & $-0.001456$ & $[-0.003237,-0.000246]$\\
Probe retention (\%) & 55.23 & 55.12 & $+0.11$ & $[-0.18,+0.42]$\\
Legal-code retention (\%) & 45.11 & 44.74 & $+0.37$ & $[-0.12,+1.01]$\\
Full-vocabulary retention (\%) & 41.97 & 41.69 & $+0.28$ & $[-0.21,+1.01]$\\
\bottomrule
\end{tabular}
\end{table}

\subsection{Detecting a lost prediction under G}
I ranked initially correct probe decisions by each score and measured
the area under the receiver operating characteristic curve (AUROC).
A positive case was incorrect after stage three. The scores use both
snapshots, without the query label or the probe weights. They identify
failures retrospectively. I averaged AUROCs equally across the 27
path--layer combinations.

\paragraph{Primary comparison.}
Write $q_i=Cv_i$. The anchored half-perimeter gave 0.759 versus 0.741
for $\|q_1-q_0\|_2$, a difference of $+0.018$ $[-0.003,+0.038]$.
Hidden displacement $\|v_1-v_0\|_2$ gave 0.706 and randomly permuting
$s_c$ gave 0.502. A simple combination reached 0.764. For
$j=\arg\max_a q_{0a}$, I added cosine displacement and the rival margin
$\max_{a\ne j}q_{1a}-q_{1j}$ after standardizing each over the unlabeled
batch. When I separated the support into 64 examples for centroids and
64 others for the probe, the primary scores fell to 0.713 and 0.697.

\begin{figure}[htbp]
\centering
\includegraphics[width=.98\linewidth]{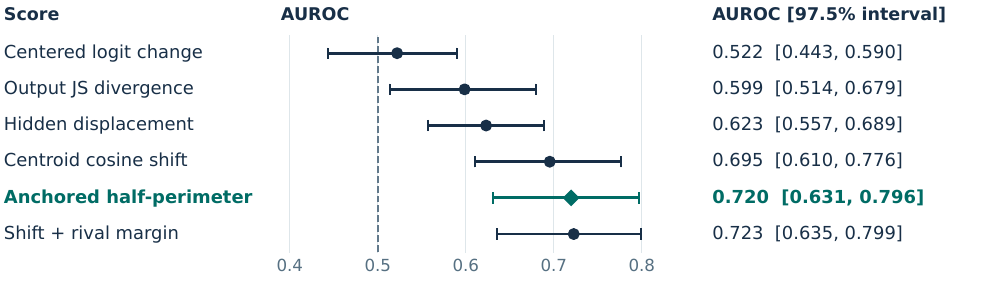}
\caption{Detecting lost probe predictions when the model keeps the same
legal answer. The dashed line marks chance. Logit change uses the norm
of the difference after centering over legal codes. The last score uses
unlabeled batch statistics. Intervals describe individual scores.}
\label{fig:detection}
\end{figure}

\paragraph{When the model keeps its answer.}
Among 2,141 initially correct probe decisions where the model's top
legal code stayed unchanged, 603 (28.2\%) became probe errors. I compared
$s_c$ with the Jensen--Shannon divergence between the two softmax
distributions over legal codes. To accommodate small subsets I weighted
each cell by its number of lost--retained pairs, with comparisons only
within cells. The AUROCs were 0.720 and 0.599, a paired difference of
$+0.121$ $[+0.060,+0.188]$ (Figure~\ref{fig:detection}).
The margin and displacement combination reached 0.723.
Agreement on the top code allows the probabilities to change.
This experiment measures access by a particular frozen reader.

\subsection{Selective correction of a frozen readout}
A large $s_c$ can reflect pre-existing distance from the template. I
subtracted that distance to obtain $s_c-r=(d+t-r)/2$. This score vanishes
when $A=B$. I used the disjoint 64/64 support split and selected the
51 highest scores among all 256 inputs in each cell, before conditioning
on initial correctness. For those inputs I passed the following modified
vector to the frozen probe.
\[
 x_1'=x_1+\|x_1-\mu\|_2\,UU^\top(v_0-v_1).
\]
This replaces the projected coordinates at the current scale. It requires
a stored coordinate vector for each revisited input. The model weights stay fixed.

Probe retention was 56.79\% without correction. A uniformly random set
of 51 gave 59.31\% in expectation. Selecting by $s_c$ gave 61.74\% and
selecting by $s_c-r$ gave 63.95\%, a gain over random selection of
$4.64$ pp $[3.07,6.32]$ conditional on the observed selections.
The simpler score $q_{0j}(q_{0j}-q_{1j})$ gave 64.19\%.
Correcting all inputs gave 69.44\%.

\paragraph{Transfer to unseen inputs.}
I also estimated a single translation from 32 earlier inputs and applied
it to every new query. I stored $U^\top(x_0-\mu)$ and approximated
the old length for the score by the support median. For each reference set I clipped the
standardized $s_c$ to $[-3,3]$ and weighted each projected correction
by the exponential of its negative score. Across six disjoint replay
sets sharing the same test panel, retention averaged 57.79\% versus
56.92\% with equal weights. This post hoc variant gained $0.87$ pp
$[0.08,1.63]$ over equal weighting, but the gain over no correction
was $1.00$ pp $[-6.34,8.21]$. Weighting by cosine displacement gave
57.80\%. The six sets do not constitute independent replications.

\subsection{Selecting a task from its input}
Task identification offers a separate way to use geometry when the
system retains distinct parameters for each task~\cite{epi}. I replaced the task instructions with the common prefix \texttt{Text:} and suffix \texttt{Code:} and ran the unadapted model once. I used the eight-position $V,H,Z$ of
Section~\ref{sec:sequential}. Each block supplied the half-perimeter $s$,
the log participation $\ell=\log_2\max\{2,\operatorname{tr}(\widehat
K_V)^2\}$, or their product. I standardized each feature on 64 training
inputs per task and fit a three-way ridge classifier to task IDs with
a squared-error sum and penalty $0.1n\|W\|_F^2$ on the classifier weights for $n=192$.

\begin{table}[htbp]
\centering\small
\caption{Task selection on 768 inputs, averaged over three training draws
(\%). Joint accuracy requires both the task and legal code to be correct.
The final column compares first-task retention at 60.24\% third-task
accuracy. The selector uses one scalar per block except in the last row.}
\label{tab:route}
\vspace{3pt}
\begin{tabular}{@{}lrrr@{}}
\toprule
Feature & Task accuracy & Joint accuracy & Matched retention\\
\midrule
Log participation $\ell$ & 55.21 & 38.24 & 24.20\\
Product $s\ell$ & 68.40 & 47.22 & 52.98\\
Half-perimeter $s$ & 72.87 & 51.04 & 61.31\\
Hidden--logit edge & 75.48 & 51.22 & 65.32\\
Hidden RMS & 81.21 & 55.38 & 76.35\\
One random axis & 89.50 & 60.76 & 91.18\\
One principal axis & 89.54 & 60.63 & 90.36\\
Three principal axes & 95.05 & 64.11 & 97.00\\
\bottomrule
\end{tabular}
\end{table}

\paragraph{Primary comparison.}
The product improved task identification by $13.19$ pp
$[8.20,18.14]$ over log participation alone. The gap persisted on
430 inputs with exactly 14 body tokens after truncation ($13.21$ pp,
averaging the three tasks equally). Half-perimeter alone did better
than the product. A single random or principal projection of the final
position was stronger still (Table~\ref{tab:route}). The principal axes come from 128 separate WikiText inputs. Task and writing style are confounded.

\paragraph{Matched selection.}
For a separate comparison, I varied the threshold on the newest task's
score minus the higher of the other two. Within each path I retained
90\% of the newest single-task model's correct legal decisions, rounded
down. Below threshold I selected the better scoring earlier task.
This uses test correctness to compare operating points. With thresholds
instead fixed at the lower tenth percentile of the newest task's
margins on 176 earlier inputs per task, the product gave 61.63\% new-task
accuracy and 49.51\% first-task retention. Log participation gave
61.07\% and 21.67\%. Selection requires three separately stored updates
and an extra forward pass. Retention here is the fraction of initially correct first-task answers recovered by selecting the right model.

\section{Computational scope and limitations}
\paragraph{What is lightweight?}
In the two-stage SST-2 experiment at 0.8B the common change is stored as 6,053,056 FP32 coefficients. The last fit adds 27,648 coefficients including the zero-padded columns, for a combined 23.20 MiB. This is a storage property. The merged model has the same shape as the original. The pilot scoring process peaked at approximately 2.12 GiB resident memory in the CPU run. A separate merged-generation check reached 3.89 GiB. These per-process measurements exclude other processes and on-disk caches. White\-ning, 28 pilots and full-vocabulary comparisons require additional computation. The study has no memory- or time-matched backpropagation baseline.

\paragraph{Evidence and next steps.}
All four checkpoints belong to one model family. The cross-size experiments use a single training draw per size and overlapping samples of the same templated binary task. A chat template or a different stopping rule could change the apparent improvement. Keeping a top prediction is also distinct from preserving its probability. The sequential experiment uses three draws at one size. Each task appears first in only one order, so its difficulty is confounded with the order of the later tasks. The probes measure the accessibility of label information to a fixed reader. I did not test long-form generation, factual recall or reasoning. The new panel reuses the same weights. Detection requires labeled support and repeated inputs.

\section{Conclusion}
Local updates followed by a final ridge fit produced five-token answers without backpropagation at all four model sizes. Much of the improvement concerned the response format. At 0.8B, adding the half-perimeter to the protection weights slightly reduced mean next-token loss on two sets of passages at fixed training accuracy and update norm. Both fits still incurred higher loss than the original model. The loss reduction depended on how I used the score and which passages I protected. Neither panel established an improvement in the fraction of originally correct predictions retained. In the sequential 0.8B experiment, I fixed two signed margins as targets and varied the third target. With the same accuracy on new tasks, a triangle area and a correct-code logit produced nearly identical retention under frozen classifiers. Three relative code logits gave the highest mean probe retention on the original panel.

On fresh inputs, the area target slightly reduced the movement of class-anchored Gram matrices. The change in probe retention remained uncertain. When the top legal answer stayed fixed, the class-anchored triangle ranked probe failures more accurately than output divergence alone. A simple combination of centroid displacement and rival margin performed similarly. In a separate task selection experiment the original product improved on log participation, but a single projection was more informative. These tests support using hidden representations to audit losses of access to earlier labels. They do not establish a retention advantage specific to triangle geometry.

\paragraph{Reproducibility.}
The accompanying ATG4LLM code contains an offline reanalysis, CPU training and evaluation scripts, and aggregate statistics. The 0.8B release uses an inclusive interval check for the final grid endpoint. A strict comparison in the original run excluded $t=2.000$ from both curves. The correction gives 230 and 232 training matches there and changes none of the selected pairs or 40 positive same-scale matches. For the larger checkpoints I compared factorized and explicitly merged updates at 752 sampled positions across 47 configurations, including the common models. All top tokens agreed. Re-evaluation at the selected scales recovered every reported training and development count. The \texttt{retention/} directory includes the follow-up plans, evaluation code and aggregate comparisons. In \texttt{sequential/}, I provide the local correction, a CPU training runner and an offline check of the paired statistics from per-item correctness indicators. The \texttt{signal/} directory provides compact per-item records and a forward runner for the new panel. The runners retrieve checkpoints and corpora separately. The code repository is \codeurl.

\paragraph{Use of generative AI.}
OpenAI ChatGPT and Codex assisted with method design, implementation, execution of the experiments, statistical analysis, literature checks, figure preparation and drafting of the manuscript.

\begingroup
\small\setlength{\parskip}{0pt}\linespread{.96}\selectfont

\endgroup
\appendix
\section{Implementation details for the 0.8B experiment}
\label{app:implementation}

\paragraph{Common pass.}
I collect statistics at the five positions predicting the answer tokens, using
gold prefixes. All layers see activations from the original model during this
pass. I apply the updates together and recompute features for the final fit.
There are $n=1{,}280$ prediction positions and $k=6$ distinct target tokens
across both answers. For the one-hot target matrix $Y$ define
$P=\operatorname{diag}(Y^\top\mathbf{1})^{-1}Y^\top$, so that $PU$ averages
rows of $U$ by target token. I write $C(U)$ for column centering,
$s(U)$ for columnwise root-mean-square values floored at $10^{-8}$,
$N(U)$ for rowwise unit normalization, and $\sigma$ for rowwise softmax.

I alternate negative and positive examples, preserving the hash order within
each class. For each consecutive block $U_b$ of 32 examples (160 positions),
I whiten the local input in sample space. With $V=C(U_b)$ and $M=VV^\top$,
\[
  \mathcal W(U_b)=\left(M+0.08\max\{\operatorname{tr}(M)/160,10^{-12}\}I
                 \right)^{-1/2}V .
\]
I concatenate blocks in their original order to form $\mathcal W(U)$.
The inverse square root uses a double-precision eigendecomposition.

\paragraph{Dense projections.}
For each of 186 maps $Z=UW^\top$ across 24 blocks, let $R=C(PZ)$.
The off-diagonal softmax $Q$ of $3N(R)N(R)^\top$ masks the diagonal
before normalization. Define
\[
 D=R-QR,\qquad L=\tanh(D/s(D)),\qquad F_0=0.65\tanh(R/s(R)).
\]
With elementwise operations and column broadcasting, the local update is
\[
  T=\big[(L+0.3(L-F_0))\odot s(D)\big]^\top P\mathcal W(U),
  \qquad
  \Delta W=0.0015\,\|W\|_F\frac{T}{\max\{\|T\|_F,10^{-12}\}} .
\]
The supervisory signal is the identity of the next token at each site.
No downstream error signal is propagated between layers.

\paragraph{Other common updates.}
For the tied embedding $E$, take $H_0$ from the original final normalized
states and let $A_0=PH_0$, $B_0=P\mathcal W(H_0)$, $S=A_0E^\top$.
Let $I_*$ be the $k$ vocabulary indices of the target tokens and $S_*$ the
corresponding columns. Initialize $Q_E=-0.55N(\sigma(S/4))$ and add
$I_k+0.18(I_k-\sigma(S_*)+\mathbf{1}\mathbf{1}^\top/k)$ to its columns
$I_*$. Divide each row $i$ of $B_0$ by
$\max\{\langle A_{0,i},B_{0,i}\rangle,10^{-4}\}$ to get $\bar B_0$.
The tied update is $0.40Q_E^\top\bar B_0$.

Each depthwise four-tap kernel receives a local correlation update. For
each channel and lag, I compute the correlation across target-token means
between the lagged input and the preactivation convolution response.
The tensor of correlations is scaled to $0.0015$ times the kernel norm,
then $1.5\times10^{-5}$ times the original kernel is subtracted.
For normalization scales and recurrent scalar parameters, let $V$ be the
local per-position channel magnitudes (RMS across heads where applicable),
$m=\log\max\{\operatorname{RMS}_{\rm rows}(V),10^{-10}\}$, and
$b=s_0(C(PV))/(\operatorname{mean}_{\rm rows}(PV)+10^{-8})$, with $s_0$
the same RMS as $s$ without a floor. I add
$0.00035\tanh(\bar m-m+0.25(b-\bar b))$, with bars denoting means across
channels. The recurrent log-rate and time-step bias use the absolute
log-decay and the sigmoid write gate, respectively. When a nonzero local
step would round back to the original FP32 value, the implementation takes
one representable step in its direction. Counts of changed entries thus
include numerically tiny changes.

\paragraph{Restricted ridge fits.}
Using the updated model, let $X$ be the training input to the last MLP
down-projection and $H$ the corresponding hidden state after the residual
addition, before final normalization. Let $E_*$ contain the updated tied
embedding rows for $I_*$. With $Z_*=\operatorname{RMSNorm}(H)E_*^\top$,
I set $A=3N(E_*)^\top$ and form the regression target
\[
  T_*=Y-0.12\,\sigma_{\neg Y}(Z_*/2)
      +0.12\left[Y-\sigma(Z_*/2)+\mathbf{1}_n\mathbf{1}_k^\top/k\right].
\]
Here $\sigma_{\neg Y}$ excludes the correct token before softmax. This
six-token target is used only for fitting. For a set of columns $J$,
$X_J$ denotes the restricted training inputs and $U_J$ the corresponding
inputs at 988 auxiliary positions. I solve
\[
 B_J=\arg\min_B\left\{
  \|X_JB^\top-T_*\|_F^2+\|U_JB^\top\|_F^2+
  \frac{0.003\|X_J\|_F^2}{n}\|B\|_F^2\right\}.
\]
I use double-precision Cholesky solves and store the factors in FP32.
Writing $d=\|AB_{\rm all}\|_F\simeq4.93951$, the additional change on
columns $J$ is $td\,AB_J/\|AB_J\|_F$ and is zero elsewhere. Each
single-group pilot uses $t=0.5$. The selected four groups are refitted
jointly before scanning $t$. The matched norm refers only to this added
matrix, up to floating-point precision. Both arms use the same common pass.

\paragraph{Exploratory tests for the larger models.}
For a paired difference written as $\widehat\Delta=\sum_g a_g/\sum_g b_g$,
let $a_g$ and $b_g$ be the numerator and denominator contributions
of cluster $g$. I used the Euclidean norm of the vector of scores
$\sqrt{G/(G-1)}(a_g-\widehat\Delta b_g)/\sum_j b_j$ as a standard error
and $G-1$ degrees of freedom for $G$ articles or news rows. For the
six-cell mean I first summed the scores of shared clusters across
checkpoints, dividing by six, and used the smallest cell degrees of
freedom. The 84 contrasts comprise 72 individual comparisons and 12
averages. The additional 180 tests cover three protection contrasts,
six size--corpus pairs and ten outcomes or subsets. For a single cell
with fewer than ten changing clusters or zero estimated variance, I
skipped the test and counted it as $p=1$ in the adjustment.

\clearpage
\section{When does the perimeter change the fit?}
Table~\ref{tab:budgets} includes every budget at which adding the half-perimeter to the clipped log participation term changes the selected set. It uses the same 28 pilot evaluations at each budget. I report the original, unmasked PTB metric to allow comparison with Table~\ref{tab:components}. The one-group result illustrates why averaging across budgets can be misleading. The product and baseline both select group 1, while clipped log participation selects group 0 and yields much higher perplexity. This single outcome would dominate the mean PPL difference. At budgets 13, 20, 21 and 26, both rules achieve 240 training successes, with at most one validation success separating them.

\begin{table}[htbp]
\centering
\caption{Exploratory refits at $t=.840$. Each pair of columns compares clipped log participation (Log) with the product (Prod). The remaining 19 budgets give identical models.}
\label{tab:budgets}
\small
\setlength{\tabcolsep}{6pt}
\begin{tabular}{rrrrrrrrr}
\toprule
 & \multicolumn{2}{c}{Train / 256} & \multicolumn{2}{c}{SST / 872} & \multicolumn{2}{c}{Kept / 977} & \multicolumn{2}{c}{PTB PPL}\\
\cmidrule(lr){2-3}\cmidrule(lr){4-5}\cmidrule(lr){6-7}\cmidrule(lr){8-9}
Groups & Log & Prod & Log & Prod & Log & Prod & Log & Prod\\
\midrule
1 & 206 & 220 & 699 & 725 & 531 & 738 & 1956.16 & 480.71\\
7 & 234 & 231 & 772 & 768 & 885 & 899 & 351.10 & 348.99\\
8 & 234 & 235 & 770 & 771 & 885 & 917 & 344.73 & 345.48\\
9 & 237 & 236 & 772 & 777 & 883 & 916 & 345.22 & 345.46\\
13 & 240 & 240 & 772 & 772 & 919 & 919 & 331.92 & 331.95\\
16 & 240 & 239 & 772 & 774 & 918 & 919 & 332.27 & 329.34\\
20 & 240 & 240 & 775 & 774 & 918 & 922 & 325.01 & 324.83\\
21 & 240 & 240 & 774 & 774 & 922 & 922 & 323.68 & 325.87\\
26 & 240 & 240 & 775 & 775 & 921 & 921 & 325.66 & 325.44\\
\bottomrule
\end{tabular}
\end{table}

\section{Sensitivity to the protection sample}
\label{app:passages}

In Section~\ref{sec:followup}, the protection term uses 32 Wikipedia
passages and eight news passages from each of four classes. For each
of five random seeds (64125 through 64129), I sampled 24 of those
Wikipedia passages and six news passages per class without replacement.
I recomputed the weights within each subsample and kept $t=.435$.
Table~\ref{tab:sampling} shows every draw. The intervals describe the
uncertainty from sampling evaluation text conditional on each fitted
pair. Overlap between the protection sets and reuse of the same
evaluation panel preclude treating the rows as independent replications.

\begin{table}[htbp]
\centering
\caption{Passage weighting on the second panel. Each pair lists
the log participation rule followed by the product. The first row
uses all 64 passages. The five subsamples each use 48.}
\label{tab:sampling}
\small
\setlength{\tabcolsep}{7pt}
\begin{tabular}{@{}lrrrr@{}}
\toprule
Sample & Train / 256 & Dev / 128 & SST / 872 & $\Delta$NLL [95\% interval]\\
\midrule
Full & 226/226 & 111/111 & 758/755 & $-.00078\;[-.00138,-.00018]$\\
1 & 225/225 & 112/111 & 760/761 & $-.00218\;[-.00298,-.00145]$\\
2 & 225/223 & 110/110 & 761/759 & $-.00162\;[-.00242,-.00089]$\\
3 & 225/225 & 111/112 & 765/758 & $-.00092\;[-.00142,-.00043]$\\
4 & 226/226 & 110/110 & 763/762 & $+.00044\;[-.00016,+.00101]$\\
5 & 225/224 & 110/110 & 763/765 & $+.00029\;[-.00067,+.00121]$\\
\bottomrule
\end{tabular}
\end{table}

\end{document}